\documentclass{article}

\usepackage[dblblindworkshop, final]{neurips_2026}

\workshoptitle{I Can't Believe It's Not Better (ICBINB): Failure Modes of AI in Biology}

\usepackage[utf8]{inputenc}
\usepackage[T1]{fontenc}
\usepackage{hyperref}
\usepackage{url}
\usepackage{booktabs}
\usepackage{amsfonts}
\usepackage{nicefrac}
\usepackage{microtype}
\usepackage{xcolor}
\usepackage{multirow}
\usepackage{tabularx}
\usepackage{graphicx}
\usepackage{array}
\usepackage{amsmath}

\title{From Performance to Decision: Evaluation, Not Architecture, Drives Virtual-Screening Conclusions}

\author{%
  Marvellous O.~Ajala \\
  Independent Researcher \\
  \texttt{ajalaoluwamayowa00@gmail.com} \\
}

\begin{document}

\maketitle

\begin{abstract}
Machine-learning virtual screening is routinely judged by accuracy and ROC-AUC on randomly split data, producing two recurring narratives: that deep learning outperforms simple baselines, and that severe class imbalance makes screening models useless. We investigate both narratives rigorously for antimalarial activity prediction on the ChEMBL Legacy dataset (65,751 train / 112,994 test compounds) under a strict structural split (Lo-Hi, Tanimoto dissimilarity $\geq 0.4$). We compare seven classical classifiers over two molecular representations with a pretrained chemical transformer (ChemBERTa-2) and three graph neural networks (GCN, GAT, MPNN), using multi-seed repeats, bootstrap confidence intervals, DeLong and paired-bootstrap tests, McNemar tests, class-weighted training, enrichment metrics (EF, BEDROC, recall@k), simulated screening campaigns, imbalance sweeps, learning curves, and a random-vs-structural split comparison. Three findings emerge. First, by ROC-AUC neither simple nor deep-learning models dominate: descriptor-based Random Forest, MLP, and XGBoost (AUC $\approx 0.68$) and the pretrained transformer ChemBERTa (0.683) form a statistically indistinguishable top cluster, while the naive GNNs are significantly worse (GAT 0.658, MPNN 0.594, GCN 0.586). This AUC-level tie, however, does not extend to the screening metrics (EF@1\%, BEDROC and top-1k purity). Second, class weighting raises recall $1.2$--$60\times$ among models with non-zero unweighted recall with $|\Delta \mathrm{ROC\text{-} AUC}|$ $\le 0.02$ loss in every model family, showing that the apparent ``catastrophic recall'' reflects default-threshold, unweighted evaluation rather than model failure. Third, ranking translates into usable screening value: top-1\% enrichment reaches $5.5\times$, and a simulated screen recovers 5\% of all actives by testing $\sim$1,000 compounds at $\sim$96\% top-1k purity.  Accuracy is uninformative (all models sit at the 0.827 majority floor) and random-split over-optimism is modest up to +0.054 AUC (and slightly negative, $\text{-}0.014$ for XGB-desc). The failure mode is the evaluation, not the models.
\end{abstract}

\section{Introduction}
\label{sec:intro}

\subsection{The problem}
\label{sec:problem}

Machine learning (ML), and deep learning in particular, has been widely promoted for molecular property prediction~\cite{huang2021,ahmad2022,su2024,tang2023,mswahili2021}, yet benchmark claims often rest on evaluation protocols that do not reflect deployment decisions~\cite{bender2024}

This paper presents a holistic, deployment-aware evaluation of machine-learning virtual screening for antimalarial drug discovery, combining an extensive number of models, representations, and evaluation protocols into a single study. Rather than asking which architecture ``wins,'' we ask how the \emph{conclusions} of a screening study depend on the evaluation itself: the choice of split, metric, threshold, and statistical test. We show that these choices dominate the apparent failure modes:  the ``deep beats simple'' versus ``simple beats deep'' narrative and the widely reported ``catastrophic recall'' under class imbalance both dissolve once the evaluation is made deployment-faithful. The result is a new evidence base for antimalarial screening and a reusable protocol for evaluating it.

\subsection{Three recurring narratives}
\label{sec:claims}

We focus on three recurring narratives in how virtual-screening papers are written and read:

\begin{enumerate}
  \item \textbf{Narrative 1 (model supremacy):} deep learning models outperforms simple classical baselines~\cite{ahmad2022,su2024,tang2023} or, in some accounts, a simple Random Forest outperforms every deep model~\cite{praski2025}, under a realistic structural split.
  \item \textbf{Narrative 2 (model collapse):} extreme class imbalance ($\sim$14--17\% actives) causes catastrophic recall ($<0.2$) and makes ranking-based screening practically useless~\cite{truchon2007,he2009}.
  \item \textbf{Narrative 3 (evaluation over-optimism):} random splits inflate performance dramatically relative to structural splits~\cite{steshin2023,fooladi2025}, so benchmark results are systematically overoptimistic.
\end{enumerate}

A fourth, meta-level question is whether standard metrics (accuracy, ROC-AUC, and precision/recall at an unstated default threshold) are actively misleading under the imbalance and structural novelty of this setting~\cite{truchon2007}.

Our contributions are a rigorous empirical test of these narratives on the ChEMBL Legacy malaria dataset and an evaluation protocol that resolves them. We find the first narrative incomplete (a statistical tie at the top, with only from-scratch GNNs behind), the second a threshold artifact (class weighting restores recall with no AUC loss), and the third only a modest boundary condition ($0.01$--$0.05$ AUC). The dominant factor shaping conclusions is the evaluation protocol: metric, threshold, and statistical inference, rather than the model family.

\section{Methods}
\label{sec:methods}

\subsection{Data and structural split}
\label{sec:data}

We use the ChEMBL Legacy malaria dataset (``MalariaData'' release, January 2013)~\cite{zdrazil2024}, curated by retaining entries with potency and IC$_{50}$ values, removing duplicates, and labeling compounds with all positive confirmatory tests as active. The canonical train set contains 65,751 compounds (9,122 active, 13.88\%) and the test set 112,994 compounds (19,582 active, 17.33\%), defining our canonical protocol. Train/test separation uses the Lo-Hi ``Hi'' structural splitter~\cite{steshin2023}: compounds with Tanimoto dissimilarity $\geq 0.4$ to the train set are placed in the evaluation pool, with a 1,219-compound validation set carved out at $\geq 0.55$ dissimilarity; the full evaluation pool forms the test set, enforcing out-of-distribution structural novelty. Note the class-prior shift between train (13.9\%) and test (17.3\%).

\subsection{Molecular representations}
\label{sec:reps}

We compare two classical representations computed with RDKit~\cite{landrum2025}: (i)~Morgan circular fingerprints (radius 2, 2,048 bits)~\cite{rogers2010}; and (ii)~217 2D physicochemical descriptors (e.g molecular weight, LogP, H-bond donors/acceptors, polar surface area), with null values replaced by 0. Graph models consume molecular graphs directly; the transformer consumes SMILES strings~\cite{ahmad2022}.

\subsection{Models}
\label{sec:models}

For fingerprints and descriptors we train seven scikit-learn~\cite{sklearn2025} classifiers: Logistic Regression (LR), Decision Tree (DT), Random Forest (RF), Gaussian Naive Bayes (GNB), XGBoost~\cite{xgboost2025}, AdaBoost, and a Multilayer Perceptron (MLP). Hyperparameters come from a tuned configuration on the validation set and are held fixed across seeds (e.g., XGBoost 400 trees, depth 6, learning rate 0.7; RF 50 trees, depth 10, max features 200; MLP one hidden layer of 100 units). For graphs we train three GNNs (GCN, GAT, MPNN) with PyTorch/PyG~\cite{pyg2025}; for SMILES we fine-tune ChemBERTa-2 (zinc-base)~\cite{ahmad2022} with HuggingFace. deep learning models are trained on a GPU in Colab.

\subsection{Metrics}
\label{sec:metrics}

We report ML focused metrics (accuracy, precision, recall, MCC, ROC-AUC) and, screening-oriented metrics designed for the ``early recognition'' problem~\cite{truchon2007}: the Enrichment Factor EF@$k$ (actives recovered in the top $k$\% relative to random expectation; random $=1.0$), BEDROC (Boltzmann-enhanced discrimination of ROC, $\alpha{=}20$ and $160.5$), recall@$k$ (fraction of the 19,582 test actives recovered in the top $k$ ranked compounds), and a simulated screening campaign (the number of top-ranked compounds that would need wet-lab testing to recover 5/10/20\% of all actives, plus the purity and EF of the top-1k). These are the deployment-relevant quantities a medicinal chemist needs (cost $=$ number tested)\cite{bender2024}

\subsection{Statistical protocol}
\label{sec:stats}

Each classical model is retrained with 5 seeds (41, 43, 47, 53, 59); MLP and AdaBoost use 2 seeds for CPU cost; all deep learning models use 5 seeds. We report means $\pm$ std. We compute 95\% AUC confidence intervals with a paired bootstrap ($n{=}1000$, resampling the 112,994 test compounds, using a vectorized Mann--Whitney-$U$ estimator), pairwise AUC differences for the top-10 models, the DeLong $z$-test for correlated AUCs across all 18 model--representation entries (153 pairs), and exact McNemar tests (continuity-corrected $\chi^2$) on default-0.5-threshold decisions (153 pairs). Bootstrap CIs are computed on seed-ensembled (probability-averaged) scores, which can differ slightly from per-seed means.

\subsection{Controls and diagnostics}
\label{sec:controls}

To separate model capacity from decision-threshold effects, we retrain with class weighting ($\texttt{class\_weight='balanced'}$ in scikit-learn, or $\texttt{scale\_pos\_weight}=6.21$, equal to the train inactive/active ratio, for XGBoost, or $\texttt{sample\_weight}$ for the MLP), keeping hyperparameters identical. We also evaluate principled operating points (Youden's $J$, maximum F1, and thresholds achieving precision 0.5/0.8). To test split-induced optimism we build a same-size stratified random split of the full 219K pool (65,751/112,994) and retrain the classical models with identical hyperparameters. To test robustness we swap imbalance severity (subsampled active:inactive ratios $1{:}1$, $1{:}3$, $1{:}6.7$ native, $1{:}20$, $1{:}100$) and training fraction (5--100\% of the canonical train).

\section{Results}
\label{sec:results}

\subsection{Canonical split: the top of the leaderboard is a statistical tie}
\label{sec:canonical}

Table~\ref{tab:canonical} reports the multi-seed results on the canonical Lo-Hi test set for all 18 model--representation combinations, together with the screening metrics (C1--C3). Descriptor-based RF (AUC 0.682), MLP (0.682), and XGBoost (0.680) lead the classical models, followed by LR (0.668); descriptor models dominate their fingerprint counterparts in every case. The pretrained transformer ChemBERTa (0.674 per seed; 0.683 ensembled) sits inside this top cluster, whereas the from-scratch GNNs are markedly lower (GAT 0.658, MPNN 0.592, GCN 0.586). Seed variance is negligible for all models (std $\leq 0.009$), so the tiny AUC gaps among the leaders must be adjudicated statistically (Section~\ref{sec:stats_res}).

\begin{figure*}[t]
\centering
\begin{minipage}[b]{0.40\textwidth}
  \centering
  \includegraphics[width=\linewidth]{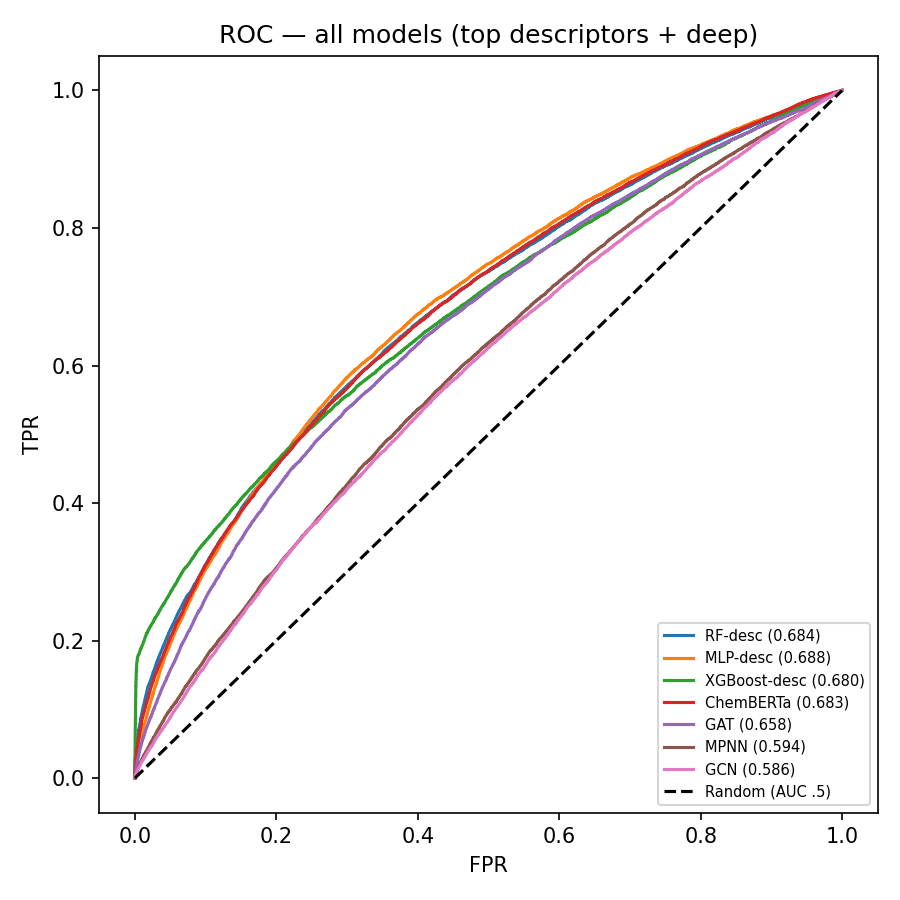}
  \caption{\label{fig:roc}(a) ROC curves on the canonical Lo-Hi test set for the leading descriptor models and all deep learning models. The top classical models and ChemBERTa overlap near AUC $\approx 0.68$; GCN/MPNN sit near the random diagonal.}
\end{minipage}\hfill
\begin{minipage}[b]{0.40\textwidth}
  \centering
  \includegraphics[width=\linewidth]{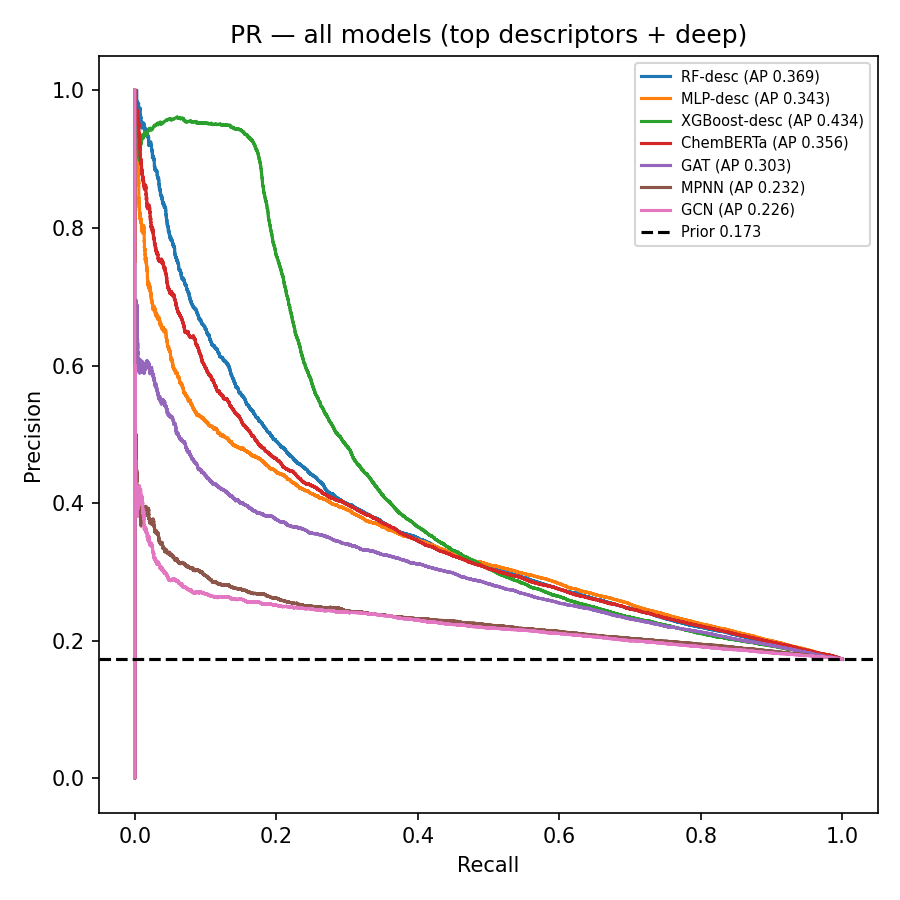}
  \caption{\label{fig:pr}(b) Precision--recall curves; dashed line marks 0.173 test prior. Top PR curves sit above prior; GCN/MPNN hug prior line.}
\end{minipage}
\end{figure*}

Figure~\ref{fig:roc} (ROC) and Figure~\ref{fig:pr} (precision--recall) confirm this visually: ChemBERTa tracks the best classical curves, GAT sits just below, GCN/MPNN closest to the random/prior lines, and every model's accuracy (0.827--0.850) is within 0.03 of the 0.827 majority-class floor (B1), accuracy carries no information; all signal lives in the ranking metrics.

\begin{table*}[t]
\centering
\footnotesize
\caption{Canonical Lo-Hi split, multi-seed results for all 18 model--representation combinations (A1), with early-enrichment screening metrics (C1--C3). AUC is the per-seed mean (std $<0.01$ for all models); Prec/Rec are at the default 0.5 threshold. \textdagger{}ChemBERTa per-seed mean AUC is 0.674; probability-averaging five seeds (as used in the statistical tests) yields 0.683.}
\label{tab:canonical}
\begin{tabular}{@{}l l r r r r r r r@{}}
\toprule
Model & Rep & ROC-AUC & BEDROC($\alpha{=}20$) & EF@1\% & recall@1k & Prec & Rec \\
\midrule
RF & desc & \textbf{0.682} & 0.383 & 4.60 & 0.042 & 0.884 & 0.026 \\
MLP & desc & \textbf{0.682} & 0.327 & 3.65 & 0.033 & 0.664 & 0.029 \\
XGBoost & desc & 0.680 & \textbf{0.528} & \textbf{5.53} & \textbf{0.049} & 0.748 & \textbf{0.204} \\
LR & desc & 0.668 & 0.287 & 3.20 & 0.028 & 0.609 & 0.008 \\
XGBoost & fp & 0.660 & 0.441 & 4.39 & 0.039 & 0.628 & 0.177 \\
AdaBoost & desc & 0.657 & 0.258 & 3.04 & 0.027 & 0.654 & 0.005 \\
LR & fp & 0.642 & 0.278 & 3.32 & 0.030 & 0.563 & 0.034 \\
MLP & fp & 0.642 & 0.329 & 4.10 & 0.037 & 0.625 & 0.073 \\
DT & desc & 0.635 & 0.275 & 3.41 & 0.030 & 0.557 & 0.062 \\
GNB & fp & 0.619 & 0.204 & 2.74 & 0.024 & 0.000 & 0.000 \\
RF & fp & 0.606 & 0.229 & 3.80 & 0.035 & \textbf{0.960} & 0.003 \\
AdaBoost & fp & 0.587 & 0.145 & 2.34 & 0.021 & 0.000 & 0.000 \\
DT & fp & 0.543 & 0.117 & 2.50 & 0.023 & 0.580 & 0.014 \\
GNB & desc & 0.500 & $-0.029$ & 0.66 & 0.006 & 0.000 & 0.000 \\
\midrule
ChemBERTa & SMILES & 0.674\textdagger & 0.349 & 4.09 & 0.037 & 0.715 & 0.038 \\
GAT & graph & 0.658 & 0.273 & 3.23 & 0.029 & 0.661 & 0.002 \\
MPNN & graph & 0.592 & 0.135 & 2.15 & 0.019 & 0.000 & 0.000 \\
GCN & graph & 0.586 & 0.119 & 2.05 & 0.018 & 0.000 & 0.000 \\
\bottomrule
\end{tabular}
\end{table*}

\subsection{Statistical adjudication (A2, A3)}
\label{sec:stats_res}

Table~\ref{tab:stats} summarizes the head-to-head significance tests. The hypothesis that a single model family dominates is \emph{not} supported by our data: RF vs.\ ChemBERTa differs by only $+0.0003$ AUC, with a bootstrap CI spanning zero and a DeLong $p=0.92$. ChemBERTa vs.\ XGBoost is likewise indistinguishable (DeLong $p=0.32$). MLP is nominally best (ensemble AUC 0.688) and its pairwise bootstrap differences are technically significant, but the DeLong test does not confirm this (MLP vs.\ ChemBERTa $p=0.15$; MLP vs.\ RF $p=0.18$), and the effect sizes ($0.004$--$0.008$) are an order of magnitude below what any deployment would care about. We read this as evidence that the four leaders are effectively tied and that \emph{which} test you run can decide ``significance.''

By contrast, the separation between the leaders and the naive GNNs is unambiguous: ChemBERTa exceeds GAT by $+0.025$ (CI $[0.021, 0.029]$), and all pairwise DeLong tests involving GCN or MPNN against the top classical models are highly significant ($p<10^{-12}$). GAT also significantly beats GCN and MPNN ($z \geq 20.6$).

At the decision level (A3), exact McNemar tests on default-0.5-threshold predictions find 132/153 pairs significantly different. The ranking and decision stories diverge: e.g., the near-all-inactive GCN/MPNN mispredict $\sim$4,000 actives that recall-prone XGBoost-desc gets right. This is exactly why threshold choice matters (Section~\ref{sec:classweight}).

\begin{table}[t]
\centering
\small
\caption{Head-to-head AUC comparisons (A2). $\Delta$AUC $=$ model A $-$ model B on seed-ensembled scores; 95\% CIs are from a paired bootstrap (1,000 resamples) restricted to the top-10 set; DeLong $z$-tests cover all pairs. ``---'' denotes pairs outside the bootstrap set (tested with DeLong only). Bold $p<0.05$.}
\label{tab:stats}
\begin{tabular}{@{}l r r r@{}}
\toprule
Comparison & $\Delta$AUC [95\% CI] & DeLong $z$ & $p$ \\
\midrule
RF-desc vs.\ ChemBERTa & $+0.0003$ [$-0.003$, $+0.004$] & $-0.10$ & 0.923 \\
ChemBERTa vs.\ XGB-desc & $+0.0031$ [$-0.001$, $+0.008$] & $0.99$ & 0.321 \\
MLP-desc vs.\ ChemBERTa & $+0.0044$ [$+0.001$, $+0.008$] & $-1.45$ & 0.148 \\
MLP-desc vs.\ RF-desc & $+0.0041$ [$+0.001$, $+0.007$] & $1.34$ & 0.179 \\
MLP-desc vs.\ XGB-desc & $+0.0075$ [$+0.003$, $+0.012$] & $2.41$ & \textbf{0.016} \\
ChemBERTa vs.\ GAT & $+0.0250$ [$+0.021$, $+0.029$] & $8.14$ & \textbf{$<0.001$} \\
ChemBERTa vs.\ GCN & $+0.097$ [---] & $31.14$ & \textbf{$<0.001$} \\
ChemBERTa vs.\ MPNN & $+0.089$ [---] & $28.81$ & \textbf{$<0.001$} \\
GAT vs.\ GCN & $+0.072$ [---] & $22.92$ & \textbf{$<0.001$} \\
GAT vs.\ MPNN & $+0.064$ [---] & $20.57$ & \textbf{$<0.001$} \\
GAT vs.\ XGB-desc & $-0.022$ [---] & $-6.97$ & \textbf{$<0.001$} \\
\bottomrule
\end{tabular}
\end{table}

\subsection{Class weighting: the ``collapse'' is a threshold artifact (B2, B3)}
\label{sec:classweight}

Table~\ref{tab:weighted} shows the decisive control. With class weighting ($\texttt{class\_weight='balanced'}$, $\texttt{scale\_pos\_weight}=6.21$, or $\texttt{sample\_weight}$), recall rises $1.2$--$60\times$ across every model family with essentially negligible ROC-AUC change ($|\Delta \mathrm{ROC\text{-}AUC}| \le 0.02$): LR-fp recall goes from 0.034 to 0.434, DT-desc from 0.062 to 0.430, RF-desc from 0.026 to 0.288, and XGB-desc from 0.204 to 0.235, at a modest precision cost. The deep learning models behave identically: GAT recall 0.002 $\rightarrow$ 0.581, GCN 0 $\rightarrow$ 0.312, MPNN 0 $\rightarrow$ 0.284, ChemBERTa 0.038 $\rightarrow$ 0.346, again with no AUC loss. Notably, weighted GAT (AUC 0.663) approaches the classical leaders. The apparent ``catastrophic recall'' is therefore a default-threshold, unweighted artifact, not a property of the models.

Consistently, at principled operating points (B3) the ranking signal yields usable recall: on RF-desc/XGB-desc, Youden's $J$ threshold (0.11 / 0.02) gives recall 0.58 / 0.48 at precision 0.28 / 0.32, and max-F1 gives F1 = 0.38 for both; recall at precision 0.5 is 0.18 (RF-desc) / 0.29 (XGB-desc) and 0.05 / 0.19 at precision 0.8 (full table at ~\ref{apdx:operating} ). No precision/recall should be quoted at an unstated default threshold.

\begin{table*}[t]
\centering
\footnotesize
\caption{Class-weighted training (B2) vs.\ unweighted, identical hyperparameters. Weighted recall rises $1.2$--$60\times$ with $|\Delta \mathrm{ROC\text{-}AUC}| \le 0.02$ loss in every model family.}
\label{tab:weighted}
\begin{tabular}{@{}l l r r r r r r@{}}
\toprule
Model & Rep & w-Rec & w-Prec & w-AUC & u-Rec & u-Prec & u-AUC \\
\midrule
DT & desc & 0.430 & 0.290 & 0.617 & 0.062 & 0.557 & 0.635 \\
DT & fp & 0.222 & 0.236 & 0.548 & 0.014 & 0.580 & 0.543 \\
LR & desc & 0.420 & 0.316 & 0.669 & 0.008 & 0.609 & 0.668 \\
LR & fp & 0.434 & 0.281 & 0.644 & 0.034 & 0.563 & 0.642 \\
RF & desc & 0.288 & 0.432 & 0.692 & 0.026 & 0.884 & 0.682 \\
RF & fp & 0.183 & 0.344 & 0.622 & 0.003 & 0.960 & 0.606 \\
XGBoost & desc & 0.235 & 0.638 & 0.677 & 0.204 & 0.748 & 0.680 \\
XGBoost & fp & 0.286 & 0.473 & 0.651 & 0.177 & 0.628 & 0.660 \\
\midrule
ChemBERTa & SMILES & 0.346 & 0.357 & 0.675 & 0.038 & 0.715 & 0.674 \\
GAT & graph & 0.581 & 0.264 & 0.663 & 0.002 & 0.644 & 0.657 \\
GCN & graph & 0.312 & 0.254 & 0.605 & 0.000 & 0.000 & 0.586 \\
MPNN & graph & 0.284 & 0.269 & 0.612 & 0.000 & 0.057 & 0.592 \\
\bottomrule
\end{tabular}
\end{table*}

\subsection{Enrichment and screening: hit lists are useful (C, E4)}
\label{sec:screening}

The ranking signal translates into real screening value. EF@1\% ranges from 0.66 (GNB-desc) to 5.53 (XGB-desc): the leading descriptor models and ChemBERTa enrich the top 1\% of the hit list $3.0$--$5.5\times$ (LR-desc 3.20, MLP-desc 3.65, RF-desc 4.60, XGB-desc 5.53) over random screening, and BEDROC($\alpha{=}20$) reaches 0.53 (XGB-desc), confirming strong \emph{early recognition}. AUC and EF rankings are largely concordant (C4); the exceptions are the all-inactive-threshold models (GNB-desc, AdaBoost-fp), which have non-trivial AUC (GNB-desc: AUC 0.500, EF@1\% 0.66 — a constant predictor; AdaBoost-fp: AUC 0.587, EF@1\% 2.34), a quantified instance of AUC masking threshold utility.

Table~\ref{tab:screening} presents the deployment-relevant simulation (E4): how many compounds must be tested to recover a target fraction of all actives, plus the purity and EF of the top-1k. XGBoost-descriptors recovers 5\% of all actives by testing only $\sim$1,021 compounds, 10\% by $\sim$2,056, and 20\% by $\sim$5,152, with a top-1k that is $\sim$96\% pure (958 true actives). RF-desc (5\% actives in $\sim$1,259 tests, 82\% purity) and MLP-desc ($\sim$1,646, 64\%) are similar. ChemBERTa is the best deep model in a screening setting (5\% of actives in $\sim$1,387 tests; top-1k purity 0.75), competitive with the top classical models; GAT sits a step below; GCN/MPNN offer only $\sim$2$\times$ enrichment. GNB-desc is the exception: it is degenerate (a constant score; §3.2) and enriches the top-1k by only 0.68$\times$, i.e. worse than random, so a model can be at or below random enrichment. These are the numbers a medicinal chemist needs: the top of the hit list is rich in true actives.

\begin{table*}[t]
\centering
\footnotesize
\caption{Simulated screening campaign (E4): $N_{5\%}$/$N_{10\%}$/$N_{20\%}$ = number of top-ranked test compounds that must be wet-lab tested to recover 5/10/20\% of the 19,582 test actives; A@1k = true actives, Pur.@1k = purity, EF@1k = enrichment factor in the top-1k. XGBoost-descriptors yields the richest hit list.}
\label{tab:screening}
\begin{tabular}{@{}l l r r r r r r@{}}
\toprule
Model & Rep & $N_{5\%}$ & $N_{10\%}$ & $N_{20\%}$ & A@1k & Pur.@1k & EF@1k \\
\midrule
XGBoost & desc & 1021 & 2056 & 5152 & 958 & 0.958 & 5.53 \\
RF & desc & 1259 & 3074 & 8181 & 816 & 0.816 & 4.71 \\
MLP & desc & 1646 & 3847 & 9131 & 643 & 0.643 & 3.71 \\
LR & desc & 1930 & 4360 & 9858 & 556 & 0.556 & 3.21 \\
XGBoost & fp & 1300 & 2749 & 6488 & 758 & 0.758 & 4.38 \\
AdaBoost & desc & 2065 & 4639 & 10829 & 525 & 0.525 & 3.03 \\
LR & fp & 1883 & 4237 & 10300 & 579 & 0.579 & 3.34 \\
MLP & fp & 1426 & 3514 & 9386 & 720 & 0.720 & 4.16 \\
DT & desc & 1718 & 4175 & 10835 & 587 & 0.588 & 3.39 \\
GNB & fp & 2389 & 5426 & 12484 & 478 & 0.478 & 2.76 \\
RF & fp & 1719 & 4835 & 12958 & 682 & 0.683 & 3.94 \\
AdaBoost & fp & 2879 & 6496 & 15094 & 412 & 0.412 & 2.38 \\
DT & fp & 3098 & 7251 & 17275 & 450 & 0.450 & 2.60 \\
GNB & desc & 6413 & 12876 & 25840 & 117 & 0.117 & 0.68 \\
\midrule
ChemBERTa & SMILES & 1387 & 3282 & 8425 & 753 & 0.753 & 4.35 \\
GAT & graph & 1862 & 4449 & 10415 & 574 & 0.574 & 3.31 \\
MPNN & graph & 3016 & 6639 & 14959 & 389 & 0.389 & 2.25 \\
GCN & graph & 3403 & 7299 & 15576 & 351 & 0.351 & 2.03 \\
\bottomrule
\end{tabular}
\end{table*}

\subsection{Random vs.\ structural split: a real but modest effect (D1)}
\label{sec:d1}
Table~\ref{tab:d1} compares, for the classical models, a same-size stratified random split against the Lo-Hi structural split (identical hyperparameters; features recomputed on the new split). Random splitting is indeed overoptimistic, but only mildly when considering ROC-AUC: $+0.01$--$+0.05$ AUC, and sometimes Lo-Hi is actually \emph{equal or better} (DT-desc $-0.005$, XGB-desc $-0.014$), however when looking at the screening performance, the effect is more pronounced with the difference ranging from $+0.52$ (DT-desc) to $+2.11$ (LR-desc). The only exception was XGB-desc that had a negative effect both metrics (XGB-desc $-0.014$AUC and $-0.23$EF@1\%). Overall, the family-level ordering (descriptors > fingerprints) is largely preserved acrossed both metrics (with the exception of the LR-desc model on EF@1\%), however, intra family ordering changes depending on splitting technique or metric used. Deep learning models were retrained only on the Lo-Hi side; the classical result already bounds the split effect. Conclusions are also stable across the five alternative Lo-Hi split draws (A4; descriptor RF AUC 0.64--0.69), so the findings are not an artifact of one split.

\begin{table}[t]
\centering
\footnotesize
\caption{Random vs.\ structural (Lo-Hi) split, same-size stratified, classical models (D1). Over-optimism is $+0.01$--$+0.05$ AUC and $-0.23$--$+2.11$ EF@1\%. The overall model ordering remains the same (with the only change being LR-desc topping the chart for random split while being third on Lo-Hi based on ROC-AUC).}
\label{tab:d1}
\begin{tabular}{@{}l l r r r r r r@{}}
\toprule
Model & Rep & Rnd AUC & Rnd EF@1\% & LoHi AUC & LoHi EF@1\% & $\Delta$AUC & $\Delta$EF@1\% \\
\midrule
RF & fp & 0.660 & 5.72 & 0.606 & 3.80 & $+0.054$ & $+1.92$ \\
DT & fp & 0.589 & 4.27 & 0.543 & 2.50 & $+0.046$ & $+1.77$ \\
LR & fp & 0.677 & 4.94 & 0.642 & 3.32 & $+0.035$ & $+1.62$ \\
LR & desc & 0.697 & 5.31 & 0.668 & 3.20 & $+0.029$ & $+2.11$ \\
RF & desc & 0.694 & 5.99 & 0.682 & 4.60 & $+0.012$ & $+1.39$ \\
XGBoost & fp & 0.660 & 5.15 & 0.660 & 4.39 & $0.000$ & $+0.76$ \\
DT & desc & 0.630 & 3.93 & 0.635 & 3.41 & $-0.005$ & $+0.52$ \\
XGBoost & desc & 0.667 & 5.30 & 0.680 & 5.53 & $-0.014$ & $-0.23$ \\
\bottomrule
\end{tabular}
\end{table}

\subsection{Robustness: imbalance and data scale do not break ranking (B5, D2)}
\label{sec:robust}

Ranking metrics are remarkably stable as imbalance severity is swept from a balanced $1{:}1$ to the extreme $1{:}100$ ratio: XGB-desc AUC stays within 0.681--0.687 with EF@1\% actually improving as imbalance returns to native (3.7 $\rightarrow$ 5.4), RF-desc stays within 0.681--0.690, and the deep learning models shift by at most 0.016 AUC (ChemBERTa even peaks at the native $1{:}6.7$ ratio). Only \emph{threshold} metrics shift with imbalance, consistent with the class-weighting result.

Learning curves (D2) show that every model, classical or deep, is still rising at 100\% of the training data; there is no crossover point within this dataset, so the ``data-hungry deep learning wins at scale'' hypothesis is untestable here. The GNN shortfall is not a data-quantity artifact: GCN/MPNN are nearly flat across training fractions (0.55--0.59 AUC) while ChemBERTa and GAT climb (0.63 $\rightarrow$ 0.66/0.67), so their ceiling is architectural/representational, supporting the ``representation matters'' reading. Full tables are in Appendix~\ref{app:extra}.

\section{Discussion: how evaluation shapes screening conclusions}
\label{sec:discussion}

Our results locate the failure in the \emph{evaluation protocol}, not in any single model family. We identify four concrete failure modes, each with a diagnostic and an actionable remedy.

\subsection{Failure mode 1: metric and threshold misuse}
\label{sec:fm1}

Accuracy is uninformative: every model sits within 0.03 of the 0.827 majority-class floor, so accuracies in the 0.80--0.85 range convey nothing about discrimination. ROC-AUC is informative for \emph{ranking} but, quoted alongside precision/recall at an unstated default 0.5 threshold, it produced the ``catastrophic recall'' narrative: the same models reach recall 0.2--0.6 under class weighting or a principled operating point at no AUC cost (B2/B3). The remedy is to report early-recognition metrics (EF@$k$, BEDROC, recall@$k$) and to quote precision/recall at an explicit operating point, a ranker with AUC 0.68 and EF@1\% of 5.5 yields a top-1k hit list $\sim$96\% pure (E4).

\subsection{Failure mode 2: statistical overclaiming}
\label{sec:fm2}

Claims that one model ``beats'' another are often based on single-seed AUC differences of $\sim$0.002--0.01. With multi-seed repeats, bootstrap CIs, and DeLong/paired-bootstrap tests, we find the leaders to be statistically indistinguishable, and even the ``significant'' differences among them depend on which test is used (MLP vs.\ ChemBERTa is significant by paired bootstrap but not by DeLong). This is a generalizable caution for the literature: pairwise rankings of models separated by $<0.01$ AUC are noise unless confirmed with paired tests on ensembled predictions and reported with confidence intervals.

\subsection{Failure mode 3: representation, not architecture, is the boundary}
\label{sec:fm3}

The meaningful separation is not ``deep vs.\ simple'' but ``descriptor/tree models and a pretrained chemical transformer vs.\ naive from-scratch GNNs and fingerprint features.'' Descriptor representations uniformly beat fingerprints for the same model family, and the pretrained transformer (ChemBERTa) performs like the best classical models, while all three from-scratch GNNs are significantly worse. Learning curves (D2) show the GNN gap persists at every training fraction, so it is not a data-quantity effect; the pretrained representations encode chemistry that the naive GNNs must learn from scratch and do not. For resource-constrained screening, a descriptor ensemble or a fine-tuned pretrained transformer is the pragmatic choice; building and training a GNN from scratch buys nothing here.

\subsection{Failure mode 4: split-induced optimism as a boundary condition}
\label{sec:fm4}

The Lo-Hi structural split is a meaningful and necessary check, but its over-optimism relative to a random split is $+0.01$--$+0.05$ AUC, a real boundary condition, not the dramatic confound sometimes implied. Notably, EF@1\% on the random split is up to $\sim$1.7$\times$ higher (DT-fp 1.71$\times$, LR-desc 1.66$\times$), so enrichment claims are the most sensitive to split choice; we recommend reporting both splits and stating the structural dissimilarity used.

\subsection{From performance validation to decision validation}
\label{sec:decision}

Bender et al.~\cite{bender2024} argue validation does not exist in isolation but within broader decisions: validating the model as an endpoint widens the disconnect. We operationalize decision-aligned validation: generic validation (ROC/accuracy at 0.5) treats the model as endpoint; decision-aligned validation asks what decision is taken with predictions. For the \emph{ranking} decision of virtual screening, EF/BEDROC/recall@k and the simulated campaign (cost = compounds tested) answer ``which $N$ should be tested?'', deselection or dosing would need different tandem metrics, and the validation data (ChEMBL, prior shift 13.9\%→17.3\%) itself contributes error.  Also worth noting is that ranking by ROC-AUC alone selects RF-desc, whose top-1k purity is 0.816; matching XGB-desc's 0.958 requires 142 more actives in the top 1,000 (and 315 more than MLP-desc's 0.643).

\subsection{Related work: how our results relate to recent benchmarks}
\label{sec:related}
Two recent, statistically rigorous evaluations align closely with ours. Fooladi et al.~\cite{fooladi2025}  (12 models, 8 datasets, 7 splits), finding scaffold splits close to random in difficulty, clustering and dissimilarity being the hardest, and weakened ID--OOD correlation under clustering. Our D1 result (Section~\ref{sec:d1}) matches: the random-to-structural drop under our Lo-Hi split is real but modest ($0.01$--$0.05$) based on AUC while higher when metric becomes screening focused (e.g EF@1\%), and model ordering is split-dependent. Praski et al.~\cite{praski2025} in a similar benchmark, 25 models against ECFP across 25 datasets (frozen embeddings, Bayesian Bradley--Terry test) finding nearly all neural models worse than or equivalent to ECFP (only CLAMP better) and GNNs weakest. We corroborate this, with three differences: they used scaffold splits, our Lo-Hi (Tanimoto $\geq$0.4) is similarity-based, so our so our AUC-level tie holds in the harder regime, though not on the screening metrics, where our ranking differs from a pure AUC ranking; the baseline matters (descriptors tie the transformer and beat fingerprints); and we add decision-aligned evaluation. Together, the three studies converge on one recommendation: evaluation must match the deployment setting, and single-split rankings are conditional on the evaluation.

\subsection{Limitations}
\label{sec:limits}

The deep learning models were evaluated only on the Lo-Hi side; a random-split re-run (which requires GPU retraining) is left to future work, though the classical models already bound the split effect. Hyperparameters for the deep learning models were not exhaustively tuned, and the per-scaffold breakdown and calibration/error audits (D3--D5) remain follow-ups. The dataset is a single, 2013 legacy benchmark; we make no claim that these conclusions transfer beyond this target or beyond the $\geq 0.4$ dissimilarity boundary. Finally, all screening quantities are in-silico estimates; they assume the test labels are correct and say nothing about the experimental tractability of the proposed compounds.

\subsection{Actionable takeaways}
\label{sec:takeaways}
\vspace{-1mm}
{\small\noindent\textbf{(1)} Report EF@$k$/BEDROC/recall@$k$ and screening cost ($N$ tested), not just accuracy/AUC; \textbf{(2)} quote precision/recall at an explicit operating point or with class weighting, never at default $0.5$ under imbalance; \textbf{(3)} use multi-seed repeats and paired tests (bootstrap/DeLong) before claiming $<0.01$ AUC superiority; \textbf{(4)} treat random-split enrichment as an upper bound and report the structural-split value alongside; \textbf{(5)} for small-to-medium data, prefer descriptor ensembles or fine-tuned pretrained models and benchmark naive GNNs against them.\par}
\vspace{-1.5mm}

\section{Conclusion}
\label{sec:conclusion}

We set out to resolve three recurring narratives about ML-based virtual screening, and our results reconcile rather than endorse them. Under a strict structural split, descriptor ensembles and a pretrained chemical transformer are statistically tied on ROC-AUC ($\leq0.009$ apart) but separated on screening utility, where XGB-desc reaches EF@1\% 5.53 and a 96\%-pure top-1k hit list; and clearly beat from-scratch GNNs ($0.59$--$0.66$); the ``catastrophic recall'' is a threshold artifact removable by class weighting (recall up $1.2 \text{–}60\times$ at $|\Delta AUC| \leq 0.02$); and the resulting hit lists are demonstrably useful (EF@1\% up to 5.5, top-1k purity up to 96\%). The random-vs-structural gap is real but modest if evaluating based on ROC-AUC value only. Taken together, this is a new, deployment-aware evaluation protocol, and a caution that in this setting the dominant factor shaping conclusions is the \emph{evaluation}: metrics, thresholds, and statistical tests, not the choice of model family.

\section*{LLM Use Disclosure}
Large language models were used to assist with drafting and editing parts of this manuscript's text, including summarizing the experimental results into the figures and tables presented here. All experimental results, statistics, and numbers were produced by the authors' code and reviewed manually.

\begin{ack}
This research was conducted without external funding. The authors declare no competing interests. We thank the ICBINB-BIO workshop and its reviewer program, whose questions motivated the decisive controls (class weighting and the random-vs-structural split comparison) that reshaped this paper.
\end{ack}

\bibliographystyle{unsrt}

\clearpage
\appendix
\section{Extended tables}
\label{app:extra}

\subsection{Full canonical metrics with threshold-based statistics (A1, B1)}
Table~\ref{tab:app_full} reproduces the complete per-model metrics on the canonical split, including accuracy, precision, recall, MCC, and the number of seeds. Accuracy is bounded by the 0.827 majority-class floor for every model (B1).

\begin{table}[h]
\centering
\scriptsize
\caption{Full canonical-split metrics (A1). AUC is mean$\pm$std across seeds.}
\label{tab:app_full}
\begin{tabular}{@{}l l r r r r r r r r r@{}}
\toprule
Model & Rep & AUC$(\pm)$ & Acc & Prec & Rec & MCC & BEDROC(20) & EF@1\% & EF@5\% & r@1000 \\
\midrule
RF & desc & 0.682$\pm$.001 & .831 & .884 & .026 & .135 & .383 & 4.60 & 3.09 & .042 \\
MLP & desc & 0.682$\pm$.000 & .829 & .664 & .029 & .114 & .327 & 3.65 & 2.73 & .033 \\
XGBoost & desc & 0.680$\pm$.000 & .850 & .748 & .204 & .338 & .528 & 5.53 & 4.20 & .049 \\
LR & desc & 0.668$\pm$.000 & .827 & .609 & .008 & .055 & .287 & 3.20 & 2.51 & .028 \\
XGBoost & fp & 0.660$\pm$.000 & .839 & .628 & .177 & .272 & .441 & 4.39 & 3.60 & .039 \\
AdaBoost & desc & 0.657$\pm$.000 & .827 & .654 & .005 & .048 & .258 & 3.04 & 2.35 & .027 \\
LR & fp & 0.642$\pm$.000 & .828 & .563 & .034 & .106 & .278 & 3.32 & 2.50 & .030 \\
MLP & fp & 0.642$\pm$.007 & .831 & .625 & .073 & .167 & .329 & 4.10 & 2.82 & .037 \\
DT & desc & 0.635$\pm$.002 & .829 & .557 & .062 & .142 & .275 & 3.41 & 2.49 & .030 \\
GNB & fp & 0.619$\pm$.000 & .827 & .000 & .000 & .000 & .204 & 2.74 & 2.08 & .024 \\
RF & fp & 0.606$\pm$.003 & .827 & .960 & .003 & .047 & .229 & 3.80 & 2.22 & .035 \\
AdaBoost & fp & 0.587$\pm$.000 & .827 & .000 & .000 & .000 & .145 & 2.34 & 1.76 & .021 \\
DT & fp & 0.543$\pm$.009 & .827 & .580 & .014 & .070 & .117 & 2.50 & 1.65 & .023 \\
GNB & desc & 0.500$\pm$.000 & .827 & .000 & .000 & .000 & $-.029$ & 0.66 & 0.88 & .006 \\
\bottomrule
\end{tabular}
\end{table}

\subsection{Deep learning models: full A1 screening metrics (mean$\pm$std over seeds)}
Table~\ref{tab:app_dl} presents the deep learning model metrics on the canonical split, including AUC, EF@1\%, EF@5\%, BEDROC(20), recall at 1000, precision, recall, and accuracy. GCN and GAT are reported both jointly in the combined row and separately by architecture.

\begin{table}[h]
\centering
\scriptsize
\caption{Deep learning models, canonical split (A1), mean$\pm$std over 5 seeds.}
\label{tab:app_dl}
\begin{tabular}{@{}l r r r r r r r r@{}}
\toprule
Model & AUC & EF@1\% & EF@5\% & BEDROC(20) & r@1000 & Prec & Rec & Acc \\
\midrule
ChemBERTa & .674$\pm$.001 & 4.09$\pm$.07 & 2.89$\pm$.03 & .349$\pm$.003 & .037$\pm$.001 & .715$\pm$.014 & .038$\pm$.002 & .831 \\
GAT & .657 & 3.24 & -- & .273 & .029 & .661 & .002 & .827 \\
GCN & .586 & 2.01 & -- & .119 & .018 & .000 & .000 & .827 \\
MPNN & .592$\pm$.003 & 2.14$\pm$.05 & 1.70$\pm$.05 & .135$\pm$.006 & .019$\pm$.001 & .057$\pm$.128 & .000 & .827 \\
\bottomrule
\end{tabular}
\end{table}

\subsection{Youden's $J$ values, max-$F_1$, and recall at fixed precision (B3)}
\label{apdx:operating}
Table~\ref{tab:operating} presents the operating points on the canonical Lo-Hi split (B3). Metrics are means over seeds (5 per model; 2 for MLP and AdaBoost), computed per run on the evaluation curve and then averaged. Youden's $J$ maximises $TPR-FPR$; max-$F_1$ maximises the $F_1$ score; the last two columns give the recall attainable at a precision target of 0.5 and 0.8. GNB-desc is degenerate (a constant score, see Section~\ref{sec:canonical}): its Youden threshold is $+\infty$, so no operating point exists and $F_1$ is undefined.

\begin{table}[t]
\centering
\footnotesize
\caption{Operating points on the canonical Lo-Hi split (B3).}
\label{tab:operating}
\begin{tabular}{@{}l l r r r r r r r@{}}
\toprule
& & \multicolumn{3}{c}{Youden's $J$} & \multicolumn{2}{c}{max-$F_1$} & \multicolumn{2}{c}{recall @ fixed precision} \\
\cmidrule(lr){3-5} \cmidrule(lr){6-7} \cmidrule(lr){8-9}
Model & Rep & threshold & recall & precision & $F_1$ & precision & prec.\ 0.5 & prec.\ 0.8 \\
\midrule
XGBoost & desc & 0.019 & 0.479 & 0.316 & 0.383 & 0.352 & 0.287 & 0.192 \\
RF      & desc & 0.111 & 0.576 & 0.282 & 0.380 & 0.304 & 0.181 & 0.045 \\
MLP     & desc & 0.106 & 0.585 & 0.281 & 0.380 & 0.292 & 0.107 & 0.008 \\
LR      & desc & 0.113 & 0.575 & 0.270 & 0.369 & 0.287 & 0.057 & 0.000 \\
XGBoost & fp   & 0.119 & 0.404 & 0.344 & 0.372 & 0.354 & 0.264 & 0.025 \\
AdaBoost& desc & 0.351 & 0.613 & 0.253 & 0.359 & 0.271 & 0.041 & 0.000 \\
LR      & fp   & 0.118 & 0.499 & 0.265 & 0.346 & 0.265 & 0.069 & 0.002 \\
MLP     & fp   & 0.121 & 0.491 & 0.268 & 0.347 & 0.268 & 0.133 & 0.018 \\
DT      & desc & 0.110 & 0.463 & 0.286 & 0.346 & 0.286 & 0.078 & 0.000 \\
GNB     & fp   & $<10^{-5}$ & 0.554 & 0.234 & 0.330 & 0.231 & 0.014 & 0.002 \\
RF      & fp   & 0.123 & 0.543 & 0.225 & 0.320 & 0.216 & 0.066 & 0.021 \\
AdaBoost& fp   & 0.371 & 0.491 & 0.221 & 0.312 & 0.207 & 0.001 & 0.000 \\
DT      & fp   & 0.126 & 0.349 & 0.216 & 0.295 & 0.173 & 0.018 & 0.000 \\
GNB     & desc & $+\infty$ & 0.000 & 0.000 & --- & --- & 0.000 & 0.000 \\
\bottomrule
\end{tabular}
\end{table}

\subsection{Imbalance severity sweep (B5)}
Table~\ref{tab:app_imb} presents the ROC-AUC for all models as the active:inactive training ratio is swept from balanced $1{:}1$ to extreme $1{:}100$. The ranking of models is stable across this range, with only threshold-based metrics shifting.

\begin{table}[t]
\centering
\scriptsize
\setlength{\tabcolsep}{3.2pt}
\caption{Imbalance severity sweep (B5): ROC-AUC and EF@1\% against the active:inactive
training ratio. Ranking (AUC) is flat across $1{:}1$--$1{:}100$; enrichment improves
monotonically from the balanced setting to the native ratio and then saturates, and only
default-threshold metrics shift with imbalance. ``Native'' denotes the canonical train
prior of $1{:}6.21$; the classical sweep's native point is $1{:}7$ (an approximation of it)
while the deep sweep uses the exact $1{:}6.2$ ratio.}
\label{tab:app_imb}
\begin{tabular}{@{}l l *{10}{r}@{}}
\toprule
& & \multicolumn{2}{c}{$1{:}1$} & \multicolumn{2}{c}{$1{:}3$} & \multicolumn{2}{c}{native}
  & \multicolumn{2}{c}{$1{:}20$} & \multicolumn{2}{c}{$1{:}100$} \\
\cmidrule(lr){3-4} \cmidrule(lr){5-6} \cmidrule(lr){7-8} \cmidrule(lr){9-10} \cmidrule(lr){11-12}
& & \multicolumn{1}{c}{AUC} & \multicolumn{1}{c}{EF@1\%} & \multicolumn{1}{c}{AUC} & \multicolumn{1}{c}{EF@1\%}
  & \multicolumn{1}{c}{AUC} & \multicolumn{1}{c}{EF@1\%} & \multicolumn{1}{c}{AUC} & \multicolumn{1}{c}{EF@1\%}
  & \multicolumn{1}{c}{AUC} & \multicolumn{1}{c}{EF@1\%} \\
Model & Rep & AUC & EF@1\% & AUC & EF@1\% & AUC & EF@1\% & AUC & EF@1\% & AUC & EF@1\% \\
\midrule
LR & desc & .665 & 3.03 & .667 & 3.17 & .668 & 3.20 & .668 & 3.20 & .668 & 3.20 \\
RF & desc & .690 & 4.01 & .685 & 4.43 & .681 & 4.60 & .681 & 4.60 & .681 & 4.60 \\
XGBoost & desc & .682 & 3.71 & .687 & 4.81 & .681 & 5.44 & .681 & 5.44 & .681 & 5.44 \\
\midrule
ChemBERTa & -- & .658 & 3.29 & .671 & 3.77 & .676 & 4.08 & .673 & 4.17 & .673 & 4.17 \\
GAT & -- & .660 & 3.17 & .659 & 3.27 & .654 & 3.31 & .654 & 3.27 & .652 & 3.27 \\
GCN & -- & .599 & 2.03 & .595 & 2.12 & .585 & 1.90 & .584 & 1.95 & .584 & 1.93 \\
MPNN & -- & .595 & 2.15 & .592 & 2.26 & .584 & 2.06 & .584 & 2.04 & .584 & 2.18 \\
\bottomrule
\end{tabular}
\end{table}

\subsection{Learning curves (D2)}
Table ~\ref{tab:app_lc} presents the learning curves for all models, showing ROC-AUC as a function of training fraction. All models are still rising at 100\% of the training data, indicating that additional data could further improve performance.

\begin{table}[h]
\centering
\scriptsize
\caption{ROC-AUC vs.\ training fraction (mean over seeds). All models are still rising at 100\%.}
\label{tab:app_lc}
\begin{tabular}{@{}l l r r r r r r@{}}
\toprule
Model & Rep & 5\% & 10\% & 25\% & 50\% & 75\% & 100\% \\
\midrule
LR & desc & .633 & .649 & .657 & .663 & .665 & .668 \\
RF & desc & .643 & .653 & .670 & .675 & .679 & .681 \\
XGBoost & desc & .602 & .614 & .625 & .648 & .667 & .685 \\
\midrule
ChemBERTa & -- & .630 & .622 & .644 & .660 & .667 & .669 \\
GAT & -- & .446 & .522 & .634 & .656 & .655 & .658 \\
GCN & -- & .554 & .559 & .568 & .575 & .582 & .586 \\
MPNN & -- & .553 & .558 & .577 & .585 & .588 & .593 \\
\bottomrule
\end{tabular}
\end{table}

\subsection{Statistical and decision-level details}
Per-model bootstrap 95\% AUC CIs and all 153 pairwise DeLong and McNemar results are available as CSV artifacts ($A2\_bootstrap\_auc\_ci.csv$, $A2\_delong.csv$, $A2\_bootstrap\_aucdiff.csv$, $A3\_mcnemar.csv$). The three leaders are bracketed by MLP-desc [0.684, 0.692], RF-desc [0.679, 0.688], ChemBERTa [0.679, 0.688], XGB-desc [0.675, 0.685]. At the default threshold, 132/153 model pairs differ significantly (McNemar), driven by contrasts such as MPNN vs.\ XGB-desc (n01 $=$ 3{,}995 vs.\ n10 $=$ 1{,}342), the ranking/decision divergence discussed in Section~\ref{sec:stats_res}.

\end{document}